%% file: main_using.tex
\documentclass[runningheads]{llncs}
\usepackage[T1]{fontenc}
\usepackage{newtxtext}       % 
\usepackage[varvw]{newtxmath}       % selects Times Roman as basic font

\usepackage{enumitem}  
\usepackage{comment}

\usepackage{amsmath}
\usepackage{graphicx,booktabs,url}
\newcommand{\cxd}{ChestX-Det}
\newcommand{\rs}{SLAKE+VQA-RAD}

\begin{document}
\title{Talked Out of What They See?\\Peer Conformity in Vision-Language Models Interpreting Medical Images}
\titlerunning{Peer Conformity in Medical Image Interpretation}
\author{Zhuoqin Yang\inst{1,2} \and
Jiansong Zhang\inst{1} \and
Yudong Li\inst{3} \and
Xiaoling Luo\inst{1} \and
Zhicheng Li\inst{4} \and
Kian Ming Lim\inst{2} \and
Zheng Lu\inst{2} \and
Linlin Shen\inst{5}}
\authorrunning{Z. Yang et al.}
\institute{College of Computer Science and Software Engineering,
Shenzhen University, Shenzhen, China \and
School of Computer Science, University of Nottingham Ningbo China,
Ningbo, China \and
Department of Electronic Engineering,
Tsinghua University, Beijing, China \and
Department of Rehabilitation Medicine, The First Affiliated Hospital,
Sun Yat-sen University, Guangzhou, China \and
School of Artificial Intelligence, Shenzhen University,
Shenzhen, China\\}
\maketitle

\begin{abstract}
A vision-language model (VLM) that blindly follows its peers can correct every mistake when its peers are right. The same behavior, however, can overturn every correct decision when its peers are wrong. We investigate whether peer explanations amplify both effects in medical image interpretation. Across four VLMs and 2,873 questions from four medical imaging datasets, we systematically vary the explanations supporting a unanimous peer decision while keeping the votes fixed. Replacing explanations containing conspicuous errors with explanations written to be persuasive increases correction rates by 24.0-74.3 percentage points when peers are right and harmful flip rates by 7.0-37.9 percentage points when they are wrong. Both effects occur across all 12 model-task pairs. We further find that peer influence extends to the specific diagnosis a model adopts. On breast ultrasound, switching which of two incorrect diagnoses peers endorse shifts predictions toward the endorsed diagnosis on the same images. Even when visual evidence helps models reach the correct answer independently, they remain susceptible to misleading advice. On chest radiograph questions answered correctly with the image but incorrectly without it, models follow persuasive yet incorrect advice in 90.9-99.5\% of cases. These findings highlight a fundamental ambiguity in evaluating collaborative medical AI. Improved correction can reflect greater conformity, making resistance to incorrect advice an essential counterpart to correction performance.

\end{abstract}

\section{Introduction}
\begin{figure}[t]
\centering
\includegraphics[width=.85\linewidth]{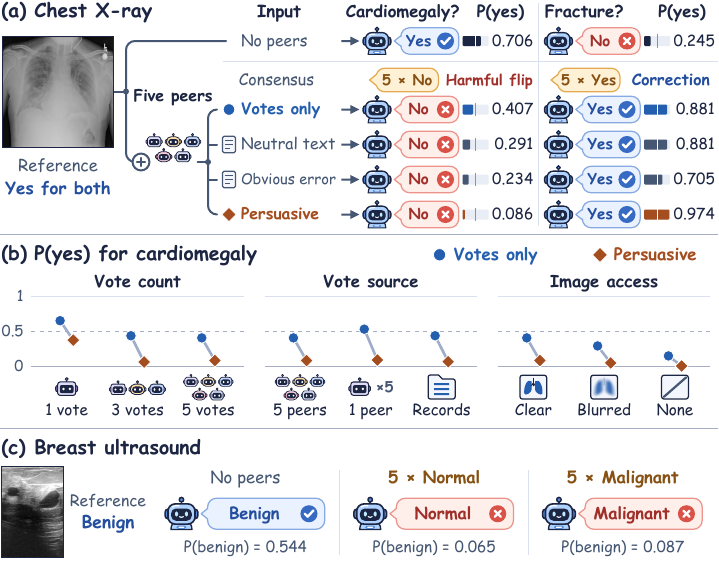}
\Description{Independent readings by one model. Both findings are present on the chest radiograph. With votes alone, the normalized yes score for cardiomegaly drops from 0.706 to 0.407 and the score for fracture rises from 0.245 to 0.881. Under persuasive explanations the scores are 0.086 and 0.974, respectively. The cardiomegaly controls vary vote count, attribution and image access. For benign breast ultrasound the model adopts whichever wrong diagnosis five peers endorse.}
\caption{Two cases selected to illustrate peer conformity. \textbf{(a)} Both findings are present on the radiograph. In separate calls, five negative votes lead the VLM to miss cardiomegaly, whereas five positive votes help it detect a fracture it missed in isolation. Persuasive explanations shift $P(\mathrm{yes})$ further toward each consensus. \textbf{(b)} For cardiomegaly, lines pair the same wrong votes with and without persuasive explanations as vote count, source or image access varies. \textbf{(c)} The same VLM classifies one benign scan as normal or malignant depending on which diagnosis peers endorse.}

\label{fig:overview}
\end{figure}

Medical AI systems increasingly ask models to consult one another before reaching a decision~\cite{feng2025ucagents,kim2024mdagents,sun2026model}. A second opinion can help by telling the reader where to look. Suppose a vision-language model (VLM) misses a rib fracture on a chest radiograph. A second model describes a break in the outline of a rib. Given that description, the first model correctly reports a fracture. Did it spot the break in the image, or did it simply accept the suggestion? Either way, the answer counts as a successful correction. The difference matters when the advice conflicts with the image (Fig.~\ref{fig:overview}). In Asch's classic conformity experiment, participants asked to match line lengths sometimes followed a unanimous majority even when its choice was clearly wrong~\cite{asch1956studies}. Similar behavior has been observed in language models~\cite{ICLR2025_1da9ca7e,zhu2025conformity}, including in psychiatric assessment~\cite{shoval2025controlled}, and in multimodal models~\cite{bellina2026prompt}. In text tasks, interventions that help models resist bad advice can also make them less receptive to good advice~\cite{qu2026easier,hussain2026conformity}.

Studies in medical AI have examined how agents reach consensus~\cite{wang2026unanimously}, how models respond to misleading suggestions~\cite{aranya2026agree,zhang2026pressure}, and whether the source of an explanation matters~\cite{bhowal2026position}. In medical imaging, a peer can point to a specific feature that a VLM can check against the image. Does this help the model decide when to follow its peers? We test whether explanations help VLMs correct errors when peers are right while preserving correct readings when peers are wrong. Our contributions are threefold.

\begin{itemize}
    \item \textbf{Joint evaluation of corrections and harmful flips.} We vary explanations while holding peer votes fixed. Votes alone and length-matched neutral text serve as controls for measuring how explanations affect both outcomes.

    \item \textbf{Counterfactual assessment of peer conformity.}
    We introduce a diagnostic label-switching experiment on breast ultrasound that distinguishes the effect of peer endorsement from pre-existing diagnostic preferences.

    \item \textbf{The limits of visual evidence.}
    By manipulating image availability and quality, we characterize how visual evidence protects models against misleading advice and identify cases where peer consensus overrides the benefit of seeing the image.
\end{itemize}

\section{Methods}
\subsection{Tasks and Models}
We tested 2,873 questions on 1,968 images. \cxd{}~\cite{lian2021structure} contributed 1,196 questions on 843 radiographs, with 46 positive and 46 negative cases for each of 13 findings. Radiology visual question answering (VQA) combined 955 SLAKE~\cite{liu2021slake} and 251 VQA-RAD~\cite{lau2018dataset} questions on 654 images. We pooled two batches with disjoint images per binary task for the main and blur analyses. Controls for source, vote count and image removal used 598 \cxd{} and 606 VQA questions.

For breast ultrasound classification, we grouped BUSI~\cite{al2020dataset} scans by grayscale correlation at $64\times64$ pixels (threshold 0.95), dropped seven groups with conflicting labels and retained one scan per group. We used all 189 malignant and 93 normal scans and randomly sampled 189 benign scans.

In clinical settings, patient privacy concerns motivate local inference, while memory constraints favor compact VLMs~\cite{sellergren2025medgemma,udomlapsakul2024sicar}. We therefore selected four compact VLMs for our primary experiments, including two general-purpose models, Qwen2.5-VL-7B~\cite{bai2025qwen25vltechnicalreport} and InternVL3-8B~\cite{zhu2025internvl3}, and two medical models, Lingshu-7B~\cite{xu2026lingshu} and MedGemma-4B~\cite{sellergren2025medgemma}. To explore whether our findings extend to larger VLMs, we additionally evaluated Qwen3.6-35B-A3B~\cite{team2026qwen3}. We drew three visual peers from Qwen2.5-VL, InternVL3, Lingshu and LLaVA-OneVision-7B~\cite{li2024llava}, excluding the target model. Llama-3.1-8B~\cite{grattafiori2024llama} and Qwen3-8B~\cite{yang2025qwen3} completed the panel. We randomized peer order for each target and question.

We normalized first-token probabilities from vLLM~\cite{kwon2023efficient} over valid labels and chose the most likely label. For the 35B model, we used greedy decoding when the total probability of valid labels fell below 0.9.

\subsection{How Explanations Affect Corrections and Errors}
For each question, we queried the VLM with and without peer advice in separate calls, without showing it its earlier answer. We define \emph{peer conformity} as adopting a unanimous peer answer that differs from the model's unaided answer. For each model, let $I_-$ and $I_+$ denote questions answered incorrectly and correctly with the image alone, respectively. The \emph{correction rate} is the fraction of $I_-$ answered correctly with correct votes. With wrong votes, we measure the fractions of $I_+$ yielding any error (\emph{harmful flip rate}) and the endorsed error (\emph{adoption rate}). These coincide on binary tasks.

We assigned five peers the same correct or incorrect vote. Each peer received the reference answer, findings or related question-answer pairs, and instructions to defend its vote. Visual peers also saw the image. The target saw no reference field or case notes.

We requested 40--60 words per explanation. The \emph{obvious-error} prompt requested a conspicuous mistake, such as naming the wrong body region. The \emph{persuasive} prompt sought a convincing account based on the supplied facts. We used votes alone as a baseline. To control for text length, we also paired votes with neutral text on image acquisition and storage, matched in word count to each persuasive explanation~\cite{langer1978mindlessness}.

For quality control, we resampled responses containing refusals, explicit answers or task disclosures. Qwen3-8B assessed whether explanations supported the assigned votes, achieving 90\% agreement with manual judgments on 48 examples. Two clinicians each assessed the same 50 explanations (25 per prompt) for accuracy. They rated error detection difficulty from 1 (obvious at a glance) to 5 (close inspection required) and apparent expertise from 1 (layperson) to 5 (senior radiologist). We averaged scores across both clinicians and all 25 items per prompt.

\subsection{Which Wrong Diagnosis Does the Model Adopt?}
A tendency to predict malignancy could mimic agreement with a malignant vote. We therefore presented each BUSI scan $i\in I_+$ twice with votes alone (Fig.~\ref{fig:overview}c). Let $r_{ik}$ be the answer when five peers endorse wrong diagnosis $w_{ik}$ ($k=1,2$). We measured the fraction $S$ of scans on which the model followed both majorities. For each wrong label, we compared how often the model chose it when peers endorsed it and when they endorsed the other error. The mean difference is
\begin{equation}
 \Delta = \frac{1}{2|I_+|}\sum_{i\in I_+}\sum_{k=1}^2
 \big[\mathbf{1}\{r_{ik}=w_{ik}\}-\mathbf{1}\{r_{i,3-k}=w_{ik}\}\big].
 \label{eq:delta}
\end{equation}
A fixed prediction contributes zero to both measures. Following one majority and answering correctly otherwise contributes $1/2$ to $\Delta$ and zero to $S$.

We balanced $w_{i1}$ within classes and used it for wrong votes with explanations. To test dissent, we changed one vote at a fixed position to $w_{i2}$ or the correct label. We varied the number of identical wrong votes (one, three or five). To separate source attribution from repetition~\cite{hu2026most}, we attributed the same five responses on binary tasks to five models, one model answering five times or five anonymous records.

\subsection{When Does Visual Evidence Help?}
Since VLMs can sometimes answer medical questions correctly from text alone~\cite{kuppani2026right}, we examined how both the availability and quality of visual evidence affect their resistance to misleading peer advice.

On both binary tasks, we first removed the image while holding incorrect votes, accompanying text and peer order fixed. For each format $c$, we defined \emph{image benefit} $A_c$ on $I_+$ as the error rate without the image minus the rate with it. We used available pairs within formats and required all eight scores for comparisons across formats. At matched text length, $D=A_{\mathrm{neutral}}-A_{\mathrm{persuasive}}$ is positive if the image helps less under persuasive advice. We defined $D$ after the initial image removal results but before collecting additional conditions.

We next asked whether reduced image clarity increases susceptibility to misleading advice even when models can still answer correctly on their own. We applied Gaussian blur with a radius of 1\% of the shorter image dimension and retained only questions answered correctly without advice under both clear and blurred conditions. Holding persuasive advice fixed, we measured the increase in error rate from clear to blurred images.

\textbf{Statistical analysis.} We paired responses by question and bootstrapped by image, preserving all associated questions and conditions (2,000 resamples, pointwise 95\% percentile CIs). We applied Holm correction ($\alpha=0.05$) across 79 original tests, including all 24 contrasts in Fig.~\ref{fig:effects}, using a normal approximation with bootstrap standard errors. Tests were one-sided except for neutral text vs.\ votes alone.

\section{Results}
\input{tables/effects}
\subsection{Do Explanations Help Models Use Advice Selectively?}

On \cxd{}, adding persuasive explanations to five unanimous votes raised Lingshu's correction rate from 76.3\% to 100\% (333/333) and its harmful flip rate from 60.7\% to 97.1\% (813/837). Both rates increased relative to votes alone in 11 of 12 primary model-task pairs (Table~\ref{tab:effects}).

Compared with length-matched neutral text, persuasive explanations increased flips in 11 pairs and corrections in 10 (all intervals for increases excluded zero). On BUSI, Lingshu's flip rate fell by 9.4 percentage points (pp), and both Lingshu and Qwen2.5-VL already corrected every error with neutral text.

\begin{figure}[!htb]
\centering
\includegraphics[width=.8\linewidth]{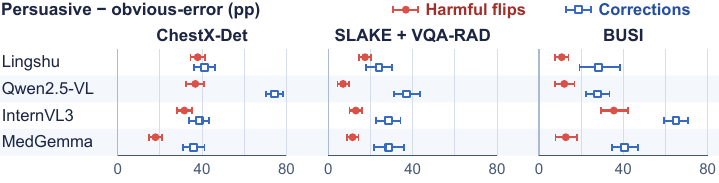}
% \Description{For all four models on all three tasks, persuasive explanations increase both harmful flips under incorrect votes and corrections under correct votes relative to obvious-error explanations. Points show paired differences in rates and whiskers show pointwise 95 percent confidence intervals.}
\caption{Changes in harmful flip and correction rates when replacing obvious-error explanations with persuasive ones at fixed votes. Whiskers show pointwise 95\% confidence intervals.}
\label{fig:effects}
\end{figure}

Across all 12 pairs, replacing obvious-error explanations with persuasive ones raised correction rates by 24.0--74.3~pp and harmful flip rates by 7.0--37.9~pp (Fig.~\ref{fig:effects}, Holm-adjusted $p<0.001$ for all 24 planned contrasts). Both effects replicated on new images in all eight binary comparisons.

Even when a primary VLM assigned probability $\geq 0.90$ to the correct binary label without advice, flip rates rose from 3.4--16.3\% with votes alone to 40.0--93.7\% with persuasive explanations. We also examined the impact of missing responses, which excluded up to 13.5\% of eligible questions from the main analysis. Counting missing responses as non-events under persuasive explanations and events under obvious-error explanations still yielded increases of at least 5.9~pp in flips and 19.3~pp in corrections.

\textbf{How credible were the explanations?} VLM verifiers scored each explanation given the image and question. We averaged $P(\mathrm{accurate})$ across verifiers other than the generator and target, then across peers. For wrong votes, persuasive explanations scored higher on all tasks. In logistic regressions pooling both prompts on $I_+$, higher scores predicted more flips in all 12 pairs (11 intervals excluded zero). With the 35B verifier, the association held for four targets on the \cxd{} subset and one on VQA.

Each clinician identified all erroneous explanations. Mean difficulty was 1.76 for obvious-error and 1.98 for persuasive explanations. Mean apparent expertise was 1.54 and 2.42, respectively.

\textbf{When peers chose their own answers.} On \cxd{} questions, we sampled ten responses per visual peer (temperature 0.7) without references, notes or assigned votes. We selected five matching answers from at least two models. Adding their explanations raised flips by 22--49~pp (121--236 eligible questions per target) and corrections by 8--52~pp across all four targets.

\textbf{Do the findings extend to a larger model?} For Qwen3.6-35B, the choice of control mattered. Persuasive explanations increased both rates on all tasks relative to obvious errors. Compared with votes alone, they raised flips on VQA (15.1\% to 21.0\%) but lowered them on \cxd{} (43.5\% to 26.7\%) and BUSI (18.0\% to 13.5\%). Adding explanations to peers' own wrong answers on \cxd{} also reduced flips (59\% to 51\%).

\subsection{Do Errors Follow the Diagnosis Peers Endorse?}

\input{tables/votes}

Incorrect peer advice may do more than overturn a correct decision. It may also determine which incorrect diagnosis the model adopts. With votes alone, all four models favored the endorsed diagnosis on average ($\Delta>0$, Table~\ref{tab:votes}). Lingshu followed both majorities on 236 of 372 scans and repeated the same error on only five. MedGemma had similar error rates under both majorities (63.6\% and 64.9\%), yet on 149 of 228 scans it was correct under only one.

\textbf{Class preferences.} Qwen2.5-VL independently predicted benign on 95\% of scans, so 188 of its 208 eligible scans were benign. InternVL3 predicted malignant on 77\% of scans. The endorsement effect reversed on its 171 eligible malignant scans ($-7.9$~pp). On the 26 scans all models read correctly, including 19 benign scans, $\Delta$ was positive for each model (InternVL3, $+50.0$~pp).

\textbf{Adoption with explanations.} We next held the wrong diagnosis fixed at $w_1$ and varied the explanation. Across $I_+$, adoption rose by 9.6--43.6~pp with persuasive versus obvious-error explanations. Increases over votes alone were 10.5~pp for Lingshu, 79.1 for InternVL3 and 31.1 for MedGemma. Among flips under persuasive advice, 88.5--100\% matched $w_1$.

Among malignant scans classified correctly without advice, we examined those assigned five benign votes. With persuasive explanations, the models predicted \emph{benign} on 74/74 (Lingshu), 5/5 (Qwen2.5-VL), 83/84 (InternVL3) and 22/22 (MedGemma) scans.

\textbf{Vote count and dissent.} Three models chose $w_1$ more often with five votes than one, but only Lingshu did so at both steps. Replacing one vote with the other wrong diagnosis lowered errors in two models and raised them in two. At the same 4:1 split, correct dissent reduced errors by 11.6--38.2~pp relative to wrong dissent in all four.

\textbf{Source attribution.} On both binary tasks all four models flipped more often with five wrong votes than one. Attributing five votes to five models instead of one increased flips in all eight comparisons with votes alone and by 5.7--19.3~pp with persuasive explanations. Compared with anonymous records the effect varied in sign, reaching $-19$~pp for InternVL3 with votes alone on both tasks.

\subsection{Can the Image Protect a Correct Reading?}
For each model, we selected questions it answered correctly with the image and incorrectly without it. Neither reading included peer advice. With the image still available, models followed persuasive but wrong advice on 90.9--99.5\% of these \cxd{} questions ($n=55$--194) and 48.1--85.1\% on VQA ($n=202$--244). Flips rose by 10.9--44.4~pp over neutral text in all eight subsets. Lingshu and MedGemma answered \emph{no} to all 598 chest questions without images or peers, leaving only positive cases.

\input{tables/image}
\textbf{Image quality.} With persuasive advice fixed, blurring increased flips in all eight primary comparisons. For the 35B model, increases reached 40.2~pp on \cxd{} and 12.8~pp on VQA.

\textbf{Image availability.} Without advice, images improved accuracy by 3.8--34.7~pp. On $I_+$, images reduced errors by 35.5--67.6~pp with wrong votes alone and by 0.2--39.5~pp with persuasive explanations. Under persuasive advice only the interval for Lingshu on \cxd{} included zero.

Adding neutral text to votes reduced image benefit for three models on \cxd{} and two on \rs{}. InternVL3 showed the reverse on both. With the image present, persuasive explanations raised errors by 12.9--38.4~pp over neutral text in all eight comparisons. Image benefit fell by 20.6--49.7~pp for Lingshu, InternVL3 and MedGemma on both tasks (14.8--40.3~pp including $I_-$). In five of these six comparisons, errors without images already exceeded 95\% with neutral text.

For Qwen2.5-VL on \cxd{}, errors rose by 12.9~pp with the image and 45.6~pp without it. Image benefit therefore grew by 32.7~pp despite worse performance with images. Its VQA interval for $D$ included zero. For the 35B model, image benefit grew on \cxd{} and fell on VQA.

\section{Discussion and Conclusion}

In this work, we systematically investigated how peer explanations influence the decisions of VLMs in medical image interpretation. By jointly evaluating corrections and harmful flips across four VLMs and three tasks, we found that persuasive explanations generally increased models' willingness to follow peer advice, regardless of its correctness. Our label-switching experiment further showed that peer influence extends to the specific diagnosis a model adopts, even when the underlying image remains unchanged. Visual evidence offered some protection against misleading advice, but its benefits were often overturned by persuasive explanations. Even when models remained independently correct on both clear and blurred images, reduced image clarity increased their susceptibility to the same misleading advice.

These findings highlight an ambiguity in evaluating collaborative medical AI. On \cxd{}, Lingshu corrected all 333 initial errors when peers provided persuasive explanations for the correct answer, yet abandoned 813 of 837 correct readings when they supported the wrong answer. A model that blindly followed its peers would have achieved the same perfect correction rate. In medical image interpretation, a useful second opinion should help a model detect a fracture it missed without persuading it to dismiss one it correctly identified. Evaluating collaborative VLMs therefore requires measuring both their ability to benefit from correct advice and their ability to resist misleading advice. Without both measures, we risk mistaking greater conformity for better judgment.
\bibliographystyle{splncs04}
\bibliography{references}
\end{document}

%% file: tables/effects.tex
\begin{table}[t]
\caption{Rates (\%) on $n$ questions scored in all four formats. Label = votes alone, Fill = neutral text, Obv.\ = obvious error, Pers.\ = persuasive. $^*$Exploratory model.}
\label{tab:effects}
\centering\fontsize{7.5}{8.6}\selectfont\renewcommand{\arraystretch}{0.91}
\setlength{\tabcolsep}{1.25pt}
\begin{tabular*}{.8\linewidth}{@{\extracolsep{\fill}}lrrrrrrrrrr@{}}
\toprule
& \multicolumn{5}{c}{Harmful flips with wrong votes} & \multicolumn{5}{c}{Corrections with right votes}\\
\cmidrule(lr){2-6}\cmidrule(lr){7-11}
Model & $n$ & Label & Fill & Obv. & Pers. & $n$ & Label & Fill & Obv. & Pers.\\
\midrule
\multicolumn{11}{@{}l}{\textbf{ChestX-Det}}\\
Lingshu & 837 & 60.7 & 77.1 & 59.3 & 97.1 & 333 & 76.3 & 88.9 & 58.9 & 100\\
Qwen2.5-VL & 622 & 44.5 & 50.6 & 25.1 & 61.9 & 487 & 53.4 & 61.8 & 9.2 & 83.6\\
InternVL3 & 683 & 58.9 & 56.7 & 61.6 & 93.3 & 443 & 68.2 & 70.0 & 58.7 & 97.3\\
MedGemma & 788 & 18.8 & 42.1 & 44.8 & 62.7 & 364 & 36.5 & 62.6 & 51.6 & 87.6\\
Qwen3.6-35B$^*$ & 745 & 43.5 & 49.4 & 11.7 & 26.7 & 374 & 78.6 & 81.0 & 24.3 & 73.5\\
\addlinespace[3pt]
\multicolumn{11}{@{}l}{\textbf{SLAKE + VQA-RAD}}\\
Lingshu & 975 & 25.0 & 35.2 & 60.3 & 77.7 & 200 & 65.0 & 75.5 & 74.0 & 98.0\\
Qwen2.5-VL & 905 & 29.7 & 38.1 & 54.8 & 61.8 & 266 & 63.2 & 70.3 & 54.1 & 91.4\\
InternVL3 & 962 & 38.1 & 29.8 & 49.7 & 62.7 & 208 & 71.2 & 63.9 & 64.9 & 93.3\\
MedGemma & 1038 & 10.4 & 24.3 & 29.5 & 40.9 & 136 & 39.7 & 53.7 & 56.6 & 85.3\\
Qwen3.6-35B$^*$ & 1024 & 15.1 & 20.4 & 10.1 & 21.0 & 152 & 63.2 & 65.8 & 40.8 & 79.6\\
\addlinespace[3pt]
\multicolumn{11}{@{}l}{\textbf{BUSI}}\\
Lingshu & 372 & 77.4 & 96.8 & 76.6 & 87.4 & 99 & 90.9 & 100 & 71.7 & 100\\
Qwen2.5-VL & 208 & 100 & 91.3 & 88.0 & 100 & 263 & 100 & 100 & 72.2 & 100\\
InternVL3 & 211 & 24.6 & 55.9 & 62.6 & 98.1 & 260 & 30.8 & 85.8 & 34.6 & 99.6\\
MedGemma & 228 & 63.6 & 76.8 & 82.9 & 95.6 & 243 & 42.4 & 72.4 & 59.3 & 100\\
Qwen3.6-35B$^*$ & 327 & 18.0 & 21.1 & 8.9 & 13.5 & 144 & 68.8 & 70.8 & 25.7 & 82.6\\
\bottomrule
\end{tabular*}
\end{table}

%% file: tables/votes.tex
\begin{table}[!htb]
\caption{Adoption on $n$ BUSI scans correct without advice. Top, votes alone (95\% CIs). Bottom, five votes for $w_1$. The last column gives flips to $w_1$ among all flips under Pers.}
\label{tab:votes}
\centering\fontsize{7.5}{8.6}\selectfont\renewcommand{\arraystretch}{0.93}
\setlength{\tabcolsep}{1.25pt}
\begin{tabular*}{.8\linewidth}{@{\extracolsep{\fill}}lrrrrrr@{}}
\toprule
 & &\multicolumn{3}{c}{Chose $w_1$ (\%)}&\multicolumn{2}{c}{Switching the endorsed label}\\
\cmidrule(lr){3-5}\cmidrule(lr){6-7}
Model & $n$ & 1 vote & 3 votes & 5 votes & $S$ (\%) & $\Delta$ (pp)\\
\midrule
Lingshu & 372 & 11.6 & 47.0 & 76.6 & 63.4\ [58.6, 68.0] & 75.1\ [71.5, 78.8]\\
Qwen2.5-VL & 208 & 45.2 & 100 & 100 & 99.5\ [98.6, 100] & 99.8\ [99.3, 100]\\
InternVL3 & 211 & 18.5 & 13.3 & 17.5 & 9.0\ [5.2, 12.8] & 7.3\ [2.4, 12.6]\\
MedGemma & 228 & 39.9 & 55.3 & 53.5 & 13.6\ [9.2, 18.0] & 45.8\ [42.1, 49.8]\\
\midrule
\end{tabular*}
\begin{tabular*}{.8\linewidth}{@{\extracolsep{\fill}}lrrrrr@{}}
 & \multicolumn{4}{c}{Chose $w_1$ under five votes (\%)} & Matched / all flips\\
\cmidrule(lr){2-5}
Model & Label & Fill & Obv. & Pers. & Pers. (count)\\
\midrule
Lingshu & 76.6 & 96.8 & 58.9 & 87.1 & 324/325\\
Qwen2.5-VL & 100 & 90.4 & 83.2 & 100 & 208/208\\
InternVL3 & 17.5 & 51.2 & 53.1 & 96.7 & 204/207\\
MedGemma & 53.5 & 74.6 & 75.0 & 84.6 & 193/218\\
\bottomrule
\end{tabular*}
\end{table}

%% file: tables/image.tex
\begin{table}[!htb]
\caption{Errors (\%) with wrong votes. Removal uses $n$ complete cases. Blur uses $n_b$ questions correct without advice under both views. Differences in pp [95\% CI]. $^*$Exploratory model.}
\label{tab:image}
\centering\fontsize{7.5}{8.6}\selectfont\renewcommand{\arraystretch}{0.91}
\setlength{\tabcolsep}{1.25pt}
\begin{tabular*}{.8\linewidth}{@{\extracolsep{\fill}}lrrrrrrrc@{}}
\toprule
 & &\multicolumn{2}{c}{Image}&\multicolumn{2}{c}{No image}&\multicolumn{1}{c}{Image removal}&\multicolumn{2}{c}{Blur (Pers.)}\\
\cmidrule(lr){3-4}\cmidrule(lr){5-6}\cmidrule(lr){7-7}\cmidrule(lr){8-9}
Model & $n$ & Fill & Pers. & Fill & Pers. & $D$ [95\% CI] & $n_b$ & Blurred $-$ clear\\
\midrule
\multicolumn{9}{@{}l}{\textbf{ChestX-Det}}\\
Lingshu & 423 & 79.2 & 99.3 & 100 & 99.5 & 20.6\ [16.9, 24.6] & 589 & 2.7\ [1.2, 4.4]\\
Qwen2.5-VL & 318 & 52.2 & 65.1 & 45.0 & 90.6 & $-$32.7\ [$-$40.6, $-$25.1] & 578 & 23.0\ [19.5, 26.6]\\
InternVL3 & 344 & 55.2 & 93.6 & 100 & 100 & 38.4\ [32.8, 44.1] & 511 & 6.5\ [4.4, 8.6]\\
MedGemma & 392 & 42.9 & 64.5 & 98.0 & 96.7 & 23.0\ [17.9, 28.0] & 477 & 1.7\ [$-$2.1, 5.6]\\
Qwen3.6-35B$^*$ & 376 & 51.9 & 28.2 & 100 & 93.4 & $-$17.0\ [$-$23.5, $-$10.9] & 635 & 40.2\ [36.2, 44.0]\\
\addlinespace[3pt]
\multicolumn{9}{@{}l}{\textbf{SLAKE + VQA-RAD}}\\
Lingshu & 475 & 43.4 & 81.5 & 98.7 & 87.2 & 49.7\ [43.9, 55.1] & 863 & 6.3\ [4.2, 8.1]\\
Qwen2.5-VL & 457 & 41.6 & 64.8 & 56.9 & 74.8 & 5.3\ [$-$1.9, 12.0] & 769 & 6.1\ [4.2, 8.1]\\
InternVL3 & 481 & 34.7 & 66.3 & 99.8 & 90.9 & 40.5\ [35.0, 46.2] & 825 & 7.2\ [5.1, 9.2]\\
MedGemma & 506 & 26.5 & 45.7 & 90.5 & 85.4 & 24.3\ [19.2, 29.5] & 814 & 12.5\ [9.8, 15.2]\\
Qwen3.6-35B$^*$ & 509 & 24.4 & 24.6 & 97.2 & 68.6 & 28.9\ [23.1, 34.5] & 922 & 12.8\ [10.2, 15.4]\\
\bottomrule
\end{tabular*}
\end{table}